%% file: main.tex
\documentclass[letterpaper]{article}
\usepackage[preprint]{aaai2027}
\usepackage[hyphens]{url}
\usepackage{graphicx}
\graphicspath{{figures/}}
\usepackage{natbib}
\usepackage{caption}
\usepackage{algorithm}
\usepackage{algorithmic}
\usepackage{amsmath}
\usepackage{amssymb}
\usepackage{booktabs}
\usepackage{multirow}
\usepackage{xcolor}

\newcommand{\resultnum}[1]{#1}

\title{CF-MoE: Decision-Aligned Credit Factorization for Mixture-of-Experts Agents}

\makeatletter
\author{
    \aaai@corrmultitrue
    Qiwei Zeng\equalcontrib\textsuperscript{\rm 1,\rm 2},\enspace
    Linhao Wang\equalcontrib\textsuperscript{\rm 2},\enspace
    Jinghao Lin\equalcontrib\textsuperscript{\rm 3},\enspace
    Kaixing Zhu\textsuperscript{\rm 2},\enspace
    Yixi Tang\textsuperscript{\rm 2},\enspace
    Jiawei Li\textsuperscript{\rm 3},\\
    Zongbo Yu\textsuperscript{\rm 3},
    Yuhao Sun\textsuperscript{\rm 3},
    Shengjie Zhu\textsuperscript{\rm 3},
    Kai Ruan\textsuperscript{\rm 4},
    Jinman Kim\corresponding\textsuperscript{\rm 5},
    Hao Wang\corresponding\textsuperscript{\rm 1,\rm 5},
    Lei Bi\corresponding\textsuperscript{\rm 1,\rm 6,\rm 7}
}
\makeatother
\affiliations{
    \textsuperscript{\rm 1}\,Shanghai Jiao Tong University,\\
    \textsuperscript{\rm 2}\,Jilin University,\\
    \textsuperscript{\rm 3}\,Northeastern University,\\
    \textsuperscript{\rm 4}\,Gaoling School of Artificial Intelligence, Renmin University of China,\\
    \textsuperscript{\rm 5}\,The University of Sydney,\\
    \textsuperscript{\rm 6}\,Inner Mongolia Maternal and Child Health Care Hospital, Hohhot, China,\\
    \textsuperscript{\rm 7}\,Zhongguancun Academy \& Zhongguancun Institute of Artificial Intelligence, Beijing, China
}

\begin{document}

\maketitle

\input{sections/0_abstract}
\input{sections/1_introduction}
\input{sections/2_related_work}
\input{sections/3_method}
\input{sections/4_experiments}
\input{sections/5_conclusion}

\bibliography{references}

\clearpage
\input{supplementary/appendix}

\end{document}

%% file: sections/0_abstract.tex
\begin{abstract}
Sparse Mixture-of-Experts (MoE) policies equip long-horizon language agents with specialized capacity for diverse interaction contexts. Such policies entail two coupled decisions for each action: selecting an expert and generating the action under that selection. Existing agentic-RL methods typically apply the same credit to both decisions. We propose \emph{CF-MoE}, which factorizes base agentic-RL credit into a context-conditioned contrast for expert selection and a complementary residual for action generation. These signals jointly optimize a contextual router and shared--private behavioral experts. At the original matched budgets, CF-MoE improves over PA-MoE in all nine Qwen3 benchmark--backbone combinations on ALFWorld, WebShop, and BFCL v4, with mean gains of 3.667 to 13.800 percentage points. On ALFWorld, factorization with shrinkage improves success when both methods receive the same local progress information.
\end{abstract}

\begin{links}
    \link{Code}{https://github.com/Nidhogg32/CF-MoE}
\end{links}

%% file: sections/1_introduction.tex
\section{Introduction}

Language agents increasingly use large language models to reason, invoke tools, and act through multi-step interaction. In long-horizon tasks, a single policy must handle diverse behavioral contexts and adapt its decisions to sparse or delayed environment feedback \cite{shridhar2021alfworldaligningtextembodied,yao2023webshopscalablerealworldweb,yao2023reactsynergizingreasoningacting}. This diversity motivates modular agent policies that can allocate different interaction contexts to specialized parameter subspaces.

\begin{figure}[t]
    \centering
    \includegraphics[width=\columnwidth]{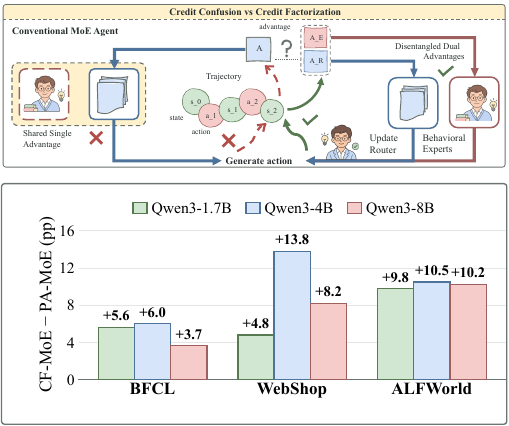}
    \caption{CF-MoE separates routing and action advantages (top). Bars show CF-MoE minus PA-MoE in percentage points at the original matched budgets in Table~\ref{tab:main_results}A (bottom).}
    \label{fig:credit-factorization-motivation}
\end{figure}

Mixture-of-Experts (MoE) models provide such modularity by activating only a subset of expert parameters for each input, enabling specialization while retaining sparse computation \cite{shazeer2017outrageouslylargeneuralnetworks,fedus2022switchtransformersscalingtrillion,jiang2024mixtralexperts}. While conventional MoE models route individual tokens, MoE-style agents can route at environment-step granularity so that one behavioral expert remains active throughout the generation of a complete action \cite{yang2026phaseawaremixtureexpertsagentic}. An MoE agent therefore makes two coupled decisions for each action: the router selects an expert for the current interaction context, and the selected expert generates the environment action.

This two-level decision process creates a credit-assignment problem that existing MoE-style agents do not explicitly resolve. Agentic-RL methods estimate credit at trajectory, step, or token granularity \cite{schulman2017proximalpolicyoptimizationalgorithms,shao2024deepseekmathpushinglimitsmathematical,ahmadian2024basicsrevisitingreinforcestyle,feng2025groupingrouppolicyoptimizationllm}, yet directly applying the resulting signal to both decisions provides no indication of which component produced the outcome. For example, an appropriate expert selection followed by a poor action may wrongly penalize the router, whereas a poor selection followed by a fortunate action may reinforce it. Reusing one undifferentiated signal thus conflates the responsibility of expert selection with that of action generation and provides ambiguous supervision to both the router and experts.

As illustrated in Figure~\ref{fig:credit-factorization-motivation}, our key insight is that credit should be separated according to the decision it evaluates, rather than duplicated across policy components. The base agentic-RL credit can be treated as shared evidence from which expert selection is assessed through a conditional contrast among comparable interaction contexts. The sample-specific credit remaining after accounting for the selected expert then evaluates action generation. This contrast--residual factorization follows the policy's decision order while preserving the dependence between its two levels.

We propose \emph{CF-MoE}, a decision-aligned credit factorization framework for sparse expert agents. At each environment step, a contextual router selects a shared--private behavioral expert to generate the full action. CF-MoE groups comparable interactions using phase descriptors and evaluates the selected expert against alternatives observed in the same context. Shrinkage estimation stabilizes these contrasts under sparse context--expert coverage, while local interaction evidence refines route and action targets before factorization. The remaining sample-specific residual supervises action generation. Decision-specific objectives jointly optimize the router, shared policy, and activated private expert while preserving the branch that generated each action.

On ALFWorld, WebShop, and BFCL v4 \citep{patil2025berkeleyfunctioncalling}, we compare task performance at matched budgets and test how credit tracks terminal success on independent continuations. We then isolate the losses and hold progress feedback fixed, replace the inference router with frozen experts, and test expert knockout and weight swaps.

Our contributions are summarized as follows:
\begin{enumerate}
    \item We propose \textbf{decision-aligned credit factorization}, which separates base agentic-RL credit into a context-conditioned expert-selection contrast and a complementary action-generation residual, resolving ambiguous supervision between the router and experts.
    \item We propose CF-MoE, a sparse-expert framework that integrates this factorization with contextual routing and shared--private behavioral experts for decision-aligned joint optimization.
    \item We evaluate CF-MoE on three benchmarks and use calibration, loss ablations, and targeted interventions to assess decision-specific credit in step-level sparse expert language policies.
\end{enumerate}

%% file: sections/2_related_work.tex
\section{Related Work}

\paragraph{Language Agents.}
Interactive agents combine reasoning, environmental feedback, and tool
calls~\citep{yao2023reactsynergizingreasoningacting,shinn2023reflexionlanguageagentsverbal,schick2023toolformerlanguagemodelsteach,li2023apibank}.
Generalist systems extend these capabilities to long-horizon real-world
tasks~\citep{jh_2603_20633,jh_2607_00248}. Specialized research agents
use multi-hop search supervision or reuse search trajectories to train
long-context reasoning~\citep{wang-etal-2026-deepmed,jh_2609_20844}.
ALFWorld, WebShop, and BFCL evaluate embodied tasks, shopping, and function
calling~\citep{shridhar2021alfworldaligningtextembodied,yao2023webshopscalablerealworldweb,patil2025berkeleyfunctioncalling}.
REAL-MED evaluates the deliverables produced in end-to-end medical
workflows~\citep{wang2026realmed}. Early-failure probes predict eventual
failure from partial rollouts~\citep{jh_2607_06503}. These approaches
evaluate or predict outcomes across an interaction. CF-MoE asks how
credit should be assigned within a step that involves both choosing
an expert and generating an action.

\paragraph{Mixture-of-Experts.}
Sparse MoE models activate subsets of parameters to specialize while
limiting computation~\citep{jacobs1991adaptive,jordan1994hierarchical,shazeer2017outrageouslylargeneuralnetworks,lepikhin2021gshard,fedus2022switchtransformersscalingtrillion,jiang2024mixtralexperts}.
PA-MoE routes behavioral LoRA experts over a shared backbone at the
environment-step level, so one expert generates the entire
action~\citep{yang2026phaseawaremixtureexpertsagentic,hu2021loralowrankadaptationlarge}.
CF-MoE uses that decision order to evaluate expert selection against
alternatives in comparable contexts and assign the residual to action generation.

\paragraph{Agentic Reinforcement Learning.}
Policy gradients and advantage estimation underpin RL
fine-tuning~\citep{williams1992simple,sutton1999policy,schulman2016gae,schulman2017proximalpolicyoptimizationalgorithms}.
PPO-based RLHF uses preference rewards, while GRPO and RLOO use group or
leave-one-out baselines~\citep{ouyang2022training,shao2024deepseekmathpushinglimitsmathematical,ahmadian2024basicsrevisitingreinforcestyle}.
GiGPO estimates both episode- and step-level advantages, and entropy-based
shaping redistributes credit at token or sequence
granularity~\citep{feng2025groupingrouppolicyoptimizationllm,tan2025gtpogrpos}.
SPO++ aligns advantage normalization with token-level loss aggregation
in asynchronous training~\citep{jh_2608_24870}. Studies of Muon in agentic RL
examine update scale and optimizer choice on embodied and coding
tasks~\citep{jh_2607_16169,jh_2610_20256}.
CoEvolve studies joint agent and data
improvement~\citep{yang2026coevolve}. Recent surveys cover LLM reward
models and entropy mechanisms in reasoning
models~\citep{wang2025rewardmodelssurvey,wang-etal-2026-survey-entropy}.

\paragraph{Decision-Specific Credit.}
Option-Critic and MAXQ study hierarchical decisions and value decomposition,
while COMA and difference rewards use counterfactual
baselines~\citep{bacon2017optioncritic,dietterich2000maxq,foerster2018coma,wolpert2001difference}.
dwDPO and Skill-CDPO emphasize informative steps in preference
learning~\citep{lin-etal-2026-dwdpo,li-etal-2026-skill-cdpo}.
SkillRubricsRL distinguishes skill execution from counterfactual retrieval
utility~\citep{huang-etal-2026-skillrubricsrl}. Counterfactual references also
appear in medical vision-language models, including prototype-guided
patch selection in EasyLens and phenotype representation relative to
normal anatomy~\citep{wang2026easylenstrainingfreeplugandplaysubtlelesion,jh_2610_10286}.
CF-MoE decomposes a shared GiGPO credit at each routed
step. It estimates an expert-selection contrast within comparable
rollout contexts, with shrinkage for sparse groups, and uses the
complementary residual to supervise action generation.

%% file: sections/3_method.tex
\section{Method}

\begin{figure*}[t]
    \centering
    \includegraphics[width=1\textwidth]{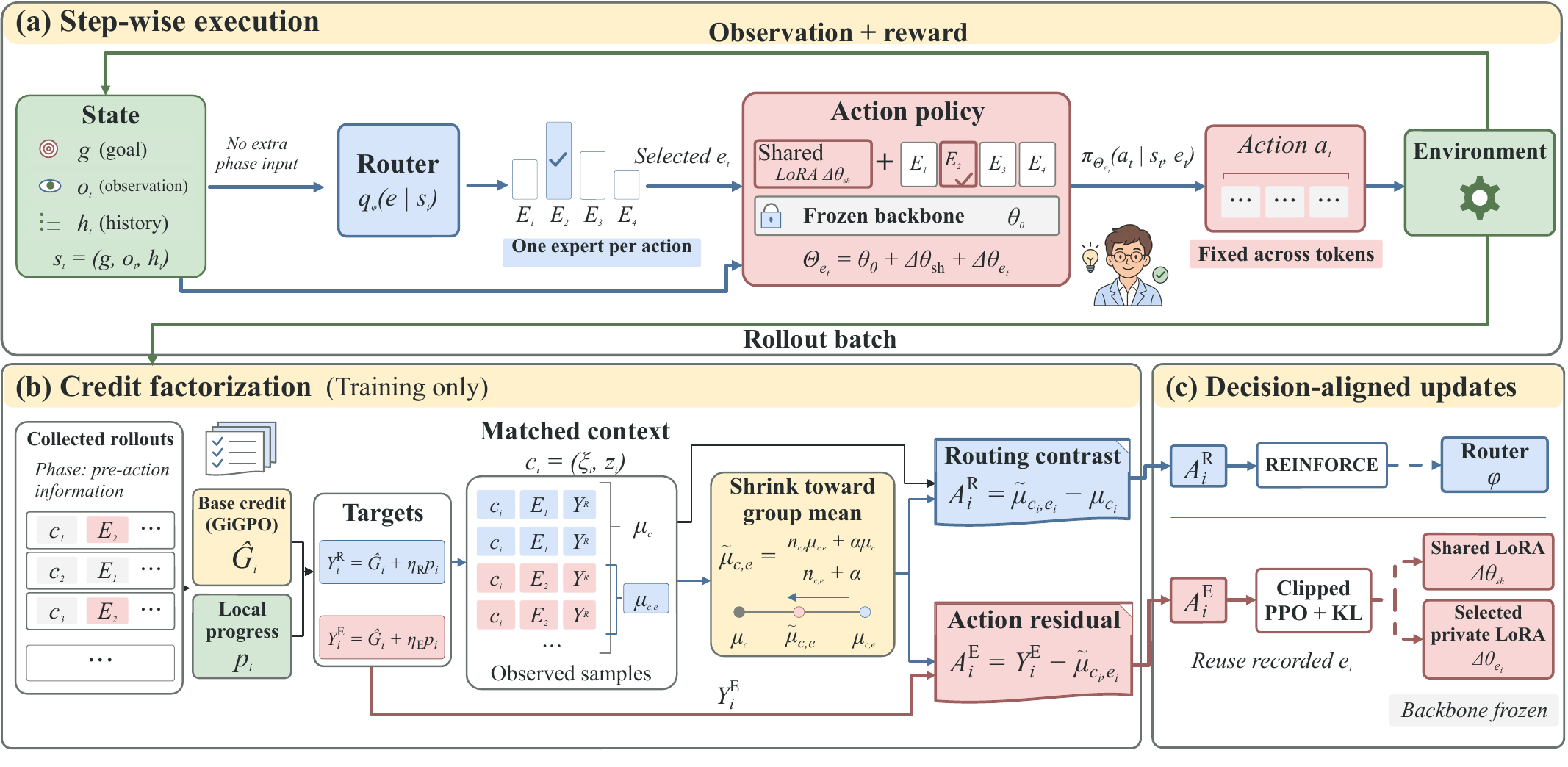}
    \caption{Overview of CF-MoE. At each step, the router selects a shared--private expert to generate the complete action. During training, the pre-action phase groups steps, and post-action progress augments the base credit. A shrunken routing contrast trains the router, and the complementary action residual trains the expert policy.}
    \label{fig:cf-moe-pipeline}
\end{figure*}

We propose \emph{Decision-Aligned Credit Factorization for Mixture-of-Experts Agents (CF-MoE)}, a framework for training sparse-expert language agents under delayed feedback. CF-MoE formulates each environment step as a two-level decision process in which a contextual router selects a behavioral expert and the selected expert generates the complete action. Rather than supervising both decisions with an undifferentiated learning signal, CF-MoE assigns responsibility-specific credit to expert selection and action generation and optimizes the router and expert policy through their respective objectives. Figure~\ref{fig:cf-moe-pipeline} provides an overview of the complete framework.

\subsection{Problem Formulation}

We first formulate CF-MoE as an expert-conditioned agent policy and identify the two decisions to which learning credit must be assigned. This formulation introduces the interaction process and then separates expert selection from action generation, providing a common foundation for the router, experts, and their respective learning objectives.

\paragraph{Agentic Decision Process.}
We consider an agent that interacts with an environment for $T$ steps under a task goal $g$. At step $t$, the agent receives an observation $o_t$ and conditions on the preceding interaction history $h_t$. We denote the resulting decision context by $s_t=(g,o_t,h_t)$ and a trajectory by
\begin{equation}
    \tau=\{(s_t,e_t,a_t,r_t,z_t,p_t)\}_{t=1}^{T},
\end{equation}
where $e_t\in\{1,\ldots,K\}$ is the selected expert, $a_t$ is the environment action, and $r_t$ is the environment reward. The phase descriptor $z_t$ is extracted from information available before the action and used only to group training samples. The local progress $p_t$ is measured after the action and used only in the training targets. At deployment the router reads $s_t$ directly, without an additional phase input.

\paragraph{Credit-Factorized Policy.}
CF-MoE factorizes the policy at each environment step into expert selection and expert-conditioned action generation:
\begin{equation}
    \pi_{\Theta}(e_t,a_t\mid s_t)
    =q_\phi(e_t\mid s_t)\,
    \pi_{\Theta_{e_t}}(a_t\mid s_t,e_t),
    \label{eq:joint-policy}
\end{equation}
where $q_\phi$ is the router and $\Theta_{e_t}$ contains the shared policy parameters and the private parameters of the selected expert. This decomposition exposes two decisions with different roles: $e_t$ determines which private parameter subspace is activated, whereas $a_t$ determines how the resulting policy acts.

CF-MoE accordingly factorizes learning credit into a router advantage $A_t^{\mathrm{R}}$ and an expert advantage $A_t^{\mathrm{E}}$. The former measures the relative value associated with selecting $e_t$ under a comparable interaction context; the latter measures the residual value of the generated action after accounting for that selection. Both advantages are estimated from the same rollout but supervise different policy components.

\subsection{Contextual Expert Routing}

The contextual router maps the complete interaction state to an expert assignment at environment-step granularity. Its role is to select the private policy subspace responsible for the current decision while leaving the environment action space unchanged. The router learns this allocation from decision-specific credit rather than from predefined expert identities or semantic labels.

\paragraph{Contextual Routing Representation.}
CF-MoE obtains a compact state representation from the shared policy encoder:
\begin{equation}
    u_t=\operatorname{sg}\!\left[
    \operatorname{Pool}\!\left(H_{\mathrm{sh}}(s_t)\right)
    \right],
    \label{eq:routing-representation}
\end{equation}
where $H_{\mathrm{sh}}$ encodes the goal, current observation, and history already contained in $s_t$, $\operatorname{Pool}(\cdot)$ extracts a fixed-dimensional summary, and $\operatorname{sg}[\cdot]$ stops route-side gradients at the shared representation. Reusing this representation keeps routing lightweight while preventing the router objective from changing the action representation merely to simplify expert selection.

\paragraph{Environment-Step Expert Selection.}
The router maps $u_t$ to a categorical distribution over $K$ experts:
\begin{equation}
    q_\phi(e\mid s_t)
    =\operatorname{softmax}\!\left(f_\phi(u_t)\right),
    \label{eq:router-distribution}
\end{equation}
where $f_\phi$ denotes the expert logits of a two-layer MLP. The implementation applies the softmax to the first $K$ logits and excludes its separate termination logit from expert selection. During training, $e_t$ is sampled from $q_\phi$ to preserve stochastic exploration over expert assignments. During inference, CF-MoE uses the highest-probability expert. Routing is performed once per environment step, and the selected expert remains fixed for all tokens of the corresponding action.

\subsection{Decision-Aligned Credit Factorization}

A trajectory outcome does not reveal whether success or failure comes from expert selection or the resulting action. CF-MoE therefore factorizes the scalar signal from the underlying agentic-RL estimator into two responsibility-specific advantages: a conditional expert contrast for the router and residual credit for the action policy. Phase descriptors refine the comparison context, while local progress signals improve the component targets.

\paragraph{Component-Specific Credit Targets.}
CF-MoE operates on the scalar step credit produced by an underlying agentic-RL estimator. During optimization, we flatten the valid interaction steps collected in the rollout batch and index them by $i$. In our implementation, we instantiate the base estimator with GiGPO \cite{feng2025groupingrouppolicyoptimizationllm}, which combines episode-level and step-level group-relative advantages. We therefore define the base credit for interaction step $i$ as
\begin{equation}
    \widehat{G}_i
    \equiv A_i^{\mathrm{GiGPO}}
    =A_i^{\mathrm{episode}}
    +\lambda_{\mathrm{step}}A_i^{\mathrm{step}},
    \label{eq:gigpo-base-credit}
\end{equation}
where $\lambda_{\mathrm{step}}$ controls the contribution of the step-level advantage. From this common evidence, CF-MoE forms route- and action-side targets as
\begin{equation}
    Y_i^{\mathrm{R}}=\widehat{G}_i+\eta_{\mathrm{R}}p_i,
    \qquad
    Y_i^{\mathrm{E}}=\widehat{G}_i+\eta_{\mathrm{E}}p_i,
    \label{eq:component-targets}
\end{equation}
When progress is enabled, $\eta_{\mathrm{R}}=\eta_{\mathrm{E}}=0.5$ and both targets equal $Y_i=\widehat{G}_i+0.5p_i$. BFCL sets $p_i=1$ for a parseable output containing a function call, and zero otherwise. WebShop and ALFWorld set $p_i=0.02$ for a valid action that changes the raw observation, and zero otherwise. The appendix defines the terminal success score $G$ used for independent calibration.

\paragraph{Conditional Routing Contrast.}
For each sample, we define a comparison context $c_i=(\xi_i,z_i)$, where $\xi_i$ identifies the anchor interaction context and $z_i$ is its phase descriptor. Let $\mathcal{I}(c)$ and $\mathcal{I}(c,e)$ denote the sets of batch samples sharing context $c$ and context--expert pair $(c,e)$, respectively, with $n_c=|\mathcal{I}(c)|$ and $n_{c,e}=|\mathcal{I}(c,e)|$. Their route-target means are
\begin{equation}
    \mu_c=\frac{1}{n_c}
    \sum_{j\in\mathcal{I}(c)}Y_j^{\mathrm{R}},
    \qquad
    \mu_{c,e}=\frac{1}{n_{c,e}}
    \sum_{j\in\mathcal{I}(c,e)}Y_j^{\mathrm{R}}.
    \label{eq:conditional-means}
\end{equation}
Matching is exact within each rollout batch. BFCL uses example ID and the function-call category from metadata. WebShop and ALFWorld use task-group ID, current raw observation, and phase. Their phases are inferred from the pre-action rendered text, which can include history. In WebShop, \texttt{buy now} takes precedence over \texttt{[prev]} or \texttt{[next]}, giving product, results, or otherwise search. In ALFWorld, \texttt{carrying} or \texttt{holding} takes precedence over \texttt{nothing happens} or \texttt{not a valid}, giving object in hand, recovery, or otherwise exploration.

\paragraph{Shrinkage-Stabilized Factorization.}
Because some context--expert groups may contain only a few samples, their empirical means can be noisy. CF-MoE therefore shrinks each expert-conditioned mean toward its corresponding context mean:
\begin{equation}
    \widetilde{\mu}_{c,e}
    =\frac{n_{c,e}\mu_{c,e}+\alpha\mu_c}
    {n_{c,e}+\alpha},
    \label{eq:shrunk-mean}
\end{equation}
We use Eq.~\ref{eq:shrunk-mean} for observed pairs with $n_{c,e}\ge 2$. For a singleton we set $\widetilde{\mu}_{c,e}=\mu_c$, yielding zero route contrast while retaining its action residual. Unobserved pairs receive no estimate or update. The component advantages are
\begin{equation}
    A_i^{\mathrm{R}}=\widetilde{\mu}_{c_i,e_i}-\mu_{c_i},
    \qquad
    A_i^{\mathrm{E}}=Y_i^{\mathrm{E}}-\widetilde{\mu}_{c_i,e_i}.
    \label{eq:factorized-advantages}
\end{equation}
When both targets equal $Y_i$, the advantages sum to $Y_i-\mu_{c_i}$. The group mean is computed on the router target. This identity applies to the common-target setting. The observed groups support conditional comparisons, whose causal interpretation depends on the comparability of matched states.

\subsection{Behavioral Experts}

The selected expert converts a discrete routing decision into the action executed in the environment. CF-MoE separates common language-agent capability from context-dependent behavior through a shared--private parameterization, allowing all decisions to benefit from a common policy component while preserving expert-specific update paths.

\paragraph{Shared--Private Sparse Parameterization.}
Let $\theta_0$ denote a frozen language-model backbone, $\Delta\theta_{\mathrm{sh}}$ a trainable low-rank update shared by all decisions, and $\Delta\theta_k$ the private low-rank update of expert $k$ \cite{hu2021loralowrankadaptationlarge}. The effective parameters for expert $k$ are
\begin{equation}
    \Theta_k=\theta_0+\Delta\theta_{\mathrm{sh}}+\Delta\theta_k.
    \label{eq:shared-private-expert}
\end{equation}
The shared update captures behavior useful across contexts, while private updates provide disjoint capacity for routing-dependent specialization.

\paragraph{Expert-Conditioned Action Generation.}
Given $e_t=k$, the corresponding shared--private policy generates the complete environment action:
\begin{equation}
    a_t\sim\pi_{\Theta_k}(\cdot\mid s_t,e_t=k).
    \label{eq:expert-policy}
\end{equation}
The expert remains fixed throughout the action, so all action tokens share the same routing decision. Consequently, expert-specific gradients flow only through $\Delta\theta_k$, whereas $\Delta\theta_{\mathrm{sh}}$ learns from every action. Specialization is induced by conditional activation and factorized credit rather than by predefined expert labels.

\subsection{Decision-Aligned Joint Optimization}

CF-MoE jointly optimizes the two policy levels while keeping each learning signal aligned with the decision it evaluates. For every interaction step, the rollout records the sampled expert $e_t$ together with the generated action $a_t$, and the same expert assignment conditions both the old and current action policies during optimization. This preserves the expert branch that generated the action, keeping $A_t^{\mathrm{R}}$ attached to the routing decision and $A_t^{\mathrm{E}}$ attached to the resulting action. Under this decision-consistent evaluation, the router is trained with its route-specific advantage, while the expert-conditioned action policy is trained with its action-specific residual and a reference-policy constraint.

\paragraph{Router Policy-Gradient Objective.}
The router is optimized with an advantage-weighted REINFORCE objective:
\begin{equation}
    \mathcal{L}_{\mathrm{R}}
    =-\mathbb{E}_{t}
    \left[
    A_t^{\mathrm{R}}
    \log q_\phi(e_t\mid s_t)
    \right].
    \label{eq:router-objective}
\end{equation}
Because $A_t^{\mathrm{R}}$ is defined relative to the corresponding context mean, this objective increases the probability of expert choices with positive routing contrast and suppresses choices with negative contrast. It therefore applies expert-selection credit directly to the router without using the action-side residual as its learning signal.

\paragraph{Clipped PPO Action Objective.}
The expert-conditioned action policy is optimized with a token-level clipped PPO objective. Let $a_{t,j}$ be token $j$ of the action generated at environment step $t$, and define
\begin{equation}
    \rho_{t,j}^{\mathrm{E}}
    =\frac{
    \pi_{\Theta_{e_t}}(a_{t,j}\mid s_t,a_{t,<j},e_t)
    }{
    \pi_{\Theta_{e_t,\mathrm{old}}}
    (a_{t,j}\mid s_t,a_{t,<j},e_t)
    }
\end{equation}
as its expert-conditioned importance ratio. Reusing the recorded expert $e_t$ in both the old and current policies ensures that the ratio compares probabilities along the same expert branch. The action-side residual is broadcast to all valid tokens of the action, yielding
\begin{equation}
\begin{aligned}
    \mathcal{L}_{\mathrm{E}}
    =-\mathbb{E}_{t,j}\big[
    \min(&\rho_{t,j}^{\mathrm{E}}A_t^{\mathrm{E}},\\
    &\operatorname{clip}(\rho_{t,j}^{\mathrm{E}},1-\epsilon,1+\epsilon)
    A_t^{\mathrm{E}})
    \big].
    \label{eq:expert-objective}
\end{aligned}
\end{equation}
For negative action advantages ($A_t^{\mathrm{E}}<0$),
we additionally apply dual clipping by taking the maximum
of the surrogate term in Eq.~\eqref{eq:expert-objective}
and $cA_t^{\mathrm{E}}$, with $c=3.0$.
The clipped ratio limits the magnitude of each policy update, improving optimization stability under noisy action-side residuals. Only the private parameters of the selected expert receive the expert-specific component of this update, whereas the shared component is optimized across all actions.

\paragraph{Unified Objective.}
The overall CF-MoE training loss combines the two component-specific policy objectives with a reference-policy regularizer:
\begin{equation}
    \mathcal{L}_{\mathrm{CF\text{-}MoE}}
    =\mathcal{L}_{\mathrm{E}}
    +\lambda_{\mathrm{R}}\mathcal{L}_{\mathrm{R}}
    +\beta\mathcal{L}_{\mathrm{KL}},
    \label{eq:complete-objective}
\end{equation}
Here, $\mathcal{L}_{\mathrm{R}}$ updates the router, whereas $\mathcal{L}_{\mathrm{E}}$ updates the shared policy component and the selected private expert. $\mathcal{L}_{\mathrm{KL}}$ discourages the updated action policy from deviating excessively from the reference policy, thereby limiting destructive policy drift during reinforcement learning. It complements PPO clipping: the clipped objective bounds each update relative to the rollout policy, while the KL regularizer anchors the action policy to the reference distribution. The coefficients $\lambda_{\mathrm{R}}$ and $\beta$ control the strengths of router learning and reference-policy regularization, respectively. Combining these objectives at the loss level retains separate credit semantics, so each advantage propagates only through the policy component responsible for the decision it evaluates.

The appendix provides the end-to-end training procedure, the limiting behavior
of the shrinkage estimator, and implementation clarifications for
decision-consistent optimization.

%% file: sections/4_experiments.tex
\section{Experiments}

\begin{table*}[t]
\centering
\setlength{\tabcolsep}{6pt}
\begin{tabular}{@{}llrrrrl@{}}
\multicolumn{7}{l}{\textbf{A.} Original budgets (WebShop: 8 updates, ALFWorld: 120 updates)} \\
\midrule
Benchmark & Qwen3 & GiGPO & PA-MoE & CF-MoE & $\Delta$ & 95\% CI (pp) \\
\hline
BFCL & 1.7B & $78.000 \pm 1.516$ & $80.708 \pm 3.401$ & $86.333 \pm 1.821$ & $+5.625$ & $[3.833, 7.417]$ \\
 & 4B & $82.750 \pm 1.850$ & $85.292 \pm 0.946$ & $91.292 \pm 1.813$ & $+6.000$ & $[4.500, 7.500]$ \\
 & 8B & $80.917 \pm 0.971$ & $85.583 \pm 1.809$ & $89.250 \pm 1.953$ & $+3.667$ & $[2.042, 5.292]$ \\
\midrule
WebShop & 1.7B & $0.600 \pm 0.693$ & $5.400 \pm 1.510$ & $10.200 \pm 1.908$ & $+4.800$ & $[3.533, 6.067]$ \\
 & 4B & $0.267 \pm 0.462$ & $13.800 \pm 2.307$ & $27.600 \pm 2.706$ & $+13.800$ & $[11.733, 15.867]$ \\
 & 8B & $1.400 \pm 0.917$ & $9.400 \pm 2.107$ & $17.600 \pm 2.307$ & $+8.200$ & $[6.600, 9.867]$ \\
\midrule
ALFWorld & 1.7B & $46.429 \pm 4.684$ & $50.952 \pm 5.167$ & $60.714 \pm 5.393$ & $+9.762$ & $[5.714, 14.048]$ \\
 & 4B & $48.571 \pm 4.684$ & $51.667 \pm 10.722$ & $62.143 \pm 5.000$ & $+10.476$ & $[5.000, 15.952]$ \\
 & 8B & $50.714 \pm 5.393$ & $55.476 \pm 10.603$ & $65.714 \pm 6.103$ & $+10.238$ & $[4.762, 15.714]$ \\
\bottomrule
\addlinespace[3pt]
\multicolumn{7}{l}{\textbf{B.} Longer budget (Qwen3-1.7B, 480 updates)} \\
\hline
Benchmark & Tasks & GiGPO & PA-MoE & CF-MoE & $\Delta \pm \mathrm{SD}$ (pp) & 95\% CI (pp) \\
\hline
WebShop & 500 & 67.600 & 81.733 & 87.333 & $+5.600 \pm 0.872$ & $[3.933, 7.333]$ \\
ALFWorld & 140 & 85.476 & 94.524 & 96.905 & $+2.381 \pm 1.487$ & $[0.952, 4.048]$ \\
\hline
\end{tabular}
\caption{Matched-budget accuracy or strict success (\%). Panel A reports
mean $\pm$ sample SD over three seeds, one pass per checkpoint. Panel B
reports means and the sample SD of the paired seed differences.
$\Delta$ is CF-MoE minus PA-MoE in percentage points (pp). The 95\% intervals resample matched
tasks at fixed checkpoints.}
\label{tab:main_results}
\end{table*}

We evaluate CF-MoE through five research questions:

\noindent\textbf{(RQ1)} Does CF-MoE improve task-level performance over an
architecture-matched MoE baseline across benchmarks and model scales?

\noindent\textbf{(RQ2)} How closely do the credit estimates track expert- and
action-conditioned terminal success on held-out anchors?

\noindent\textbf{(RQ3)} Do decision-aligned losses deliver route and action credit to
their intended policy components?

\noindent\textbf{(RQ4)} Does the resulting router select experts with higher
counterfactual value?

\noindent\textbf{(RQ5)} Do the routed experts acquire distinct and causally useful
capabilities?

Unless stated otherwise, comparisons match backbone, initialization, training
data, update count, rollout budget, and decoding configuration.

\subsection{Experimental Setup}

\noindent\textbf{Benchmarks and protocol.}
We evaluate structured tool use on BFCL, long-horizon web interaction on
WebShop, and embodied text interaction on ALFWorld. Together, they vary the
number of decisions, reward delay, and the need to change behavior across
trajectory phases. We use Qwen3-1.7B, Qwen3-4B, and Qwen3-8B as base models
\cite{yang2025qwen3}.

The standard RL baseline is GiGPO. PA-MoE matches the architecture and uses
shared credit~\citep{yang2026phaseawaremixtureexpertsagentic}. Each of three
seeds contributes one final-checkpoint pass on 800 BFCL examples, 500 WebShop
tasks, or 140 ALFWorld tasks (Table~\ref{tab:appendix-benchmark-protocol}).
SD measures seed variation. The 95\% intervals pair tasks at fixed checkpoints.

With shared adapter $S$, private expert $P$, and router $R$, total and
per-action trainable counts are $S+4P+R$ and $S+P+R$, excluding the
backbone. At 1.7B the router count is $R=2{,}103{,}301$ under the linear
layer counting convention. PA-MoE and CF-MoE use zero extra method-specific
tuning trials.

\subsection{Overall Effectiveness and Generality}

CF-MoE improves over PA-MoE in all nine original-budget comparisons
(Table~\ref{tab:main_results}A and Figure~\ref{fig:credit-factorization-motivation}).
At 1.7B, gains on BFCL, WebShop, and ALFWorld are 5.625, 4.800, and 9.762
percentage points, respectively. Gains range from 3.667 on BFCL 8B
to 13.800 on WebShop 4B. All three WebShop 4B seed pairs improve
(paired-gain SD of 4.015 percentage points).

At 480 updates (Table~\ref{tab:main_results}B), PA-MoE reaches 81.733\%
on WebShop and 94.524\% on ALFWorld. CF-MoE reaches 87.333\% and 96.905\%,
gains of 5.600 ($[3.933,7.333]$) and 2.381 ($[0.952,4.048]$) percentage
points, respectively. The ALFWorld gain is smaller than at 120 updates
(9.762 percentage points). These comparisons describe the measured budgets.

\subsection{Counterfactual Credit Grounding}

We score independent continuations with terminal success $G\in\{0,1\}$.
At each held-out anchor, the route reference subtracts the mean value across
experts from the selected expert's value. The action reference subtracts the
expert's value from the first action's value. Both estimated and reference
credits use the same score, weights, and centering before loss normalization.
The appendix details the sampling protocol.

\begin{table}[t]
\centering
\small
\setlength{\tabcolsep}{1mm}
\begin{tabular}{@{}lrrrrr@{}}
\toprule
& \multicolumn{4}{c}{Routing} & Action \\
\cmidrule(lr){2-5}
Estimator & Sign & $\rho$ & AUROC & MAE & $\rho$ \\
\midrule
Shared trajectory & 55.00 & 0.105 & 0.551 & 15.09 & $-0.008$ \\
Raw contrast & 67.50 & 0.600 & 0.763 & 13.98 & $-0.008$ \\
+ Shrinkage & 67.50 & 0.606 & 0.766 & 11.75 & 0.205 \\
\bottomrule
\end{tabular}
\caption{Credit alignment with terminal success. Sign agreement is in percent,
MAE is in percentage points, and $\rho$ is Spearman correlation.}
\label{tab:credit_grounding}
\end{table}

The raw contrast raises route Spearman correlation from 0.105 to 0.600.
With shrinkage, route MAE falls from 13.98 to 11.75 percentage points,
sign agreement stays at 67.50\%, and action correlation rises from
$-0.008$ to 0.205.

\subsection{Decision-Aligned Objective Ablation}

\begin{table}[t]
\centering
\small
\setlength{\tabcolsep}{1mm}
\begin{tabular}{@{}lccr@{}}
\toprule
Variant & Action fact. & Route loss & Success (\%) \\
\midrule
L00: original objective & off & off & 46.429 \\
L10: action only & on & off & 55.476 \\
L01: route only & off & on & 54.286 \\
L11: both enabled & on & on & 60.714 \\
\midrule
Swapped targets & on & on & 47.857 \\
Rerouted targets & on & on & 49.286 \\
\bottomrule
\end{tabular}
\caption{ALFWorld loss ablations. Swapped targets exchange the two credits.
Rerouted targets resample the expert when evaluating the losses.}
\label{tab:loss_ablation}
\end{table}

Enabling both components improves success by 14.286, 5.238, and
6.429 percentage points over L00, action-only, and route-only, respectively
(Table~\ref{tab:loss_ablation}).
The ablations apply progress to the enabled factorized targets.
Table~\ref{tab:loss-trajectory} reports the 40-, 80-, and 120-update results.

We separately hold progress input fixed while training both routers on
ALFWorld (Qwen3-1.7B, three seeds, 120 updates and 140 tasks). Factorization
with shrinkage improves over shared credit from 50.952\% to 58.810\%
with progress off and from 54.286\% to 60.714\% with progress on.
The gains are 7.857 and 6.429 percentage points, with 95\% CIs of
$[3.810,11.905]$ and $[2.143,10.714]$, respectively.

\subsection{Router Alignment and Intervention}

To answer RQ4, we freeze all expert and action parameters and replace only the
inference router. The oracle and anti-oracle select the highest- and lowest-value
expert under matched rollouts that force the first expert at the same
pre-action anchor. Random and frozen routers control
for expert capacity without learned selection; weight permutation tests whether
the learned router depends on the identities of its trained experts.

\begin{table}[t]
\centering
\small
\setlength{\tabcolsep}{1mm}
\begin{tabular}{@{}lrrrrr@{}}
\toprule
Policy & Succ. & Top-1 &
$\rho$ & Regret & Gap closed \\
\midrule
Oracle & \resultnum{67.9} & \resultnum{100.0} &
\resultnum{1.00} & \resultnum{0.000} & \resultnum{100.0} \\
\textbf{Learned} & \resultnum{\textbf{60.7}} &
\resultnum{\textbf{68.3}} & \resultnum{\textbf{0.58}} &
\resultnum{\textbf{0.118}} & \resultnum{\textbf{60.2}} \\
Frozen initial & \resultnum{51.2} & \resultnum{31.4} &
\resultnum{0.09} & \resultnum{0.221} & \resultnum{7.7} \\
Uniform random & \resultnum{49.8} & \resultnum{25.0} &
\resultnum{0.00} & \resultnum{0.247} & \resultnum{0.0} \\
Weight permutation & \resultnum{48.9} & \resultnum{24.7} &
\resultnum{0.02} & \resultnum{0.255} & \resultnum{0.0} \\
Anti-oracle & \resultnum{38.6} & \resultnum{0.0} &
\resultnum{-1.00} & \resultnum{0.432} & \resultnum{0.0} \\
\bottomrule
\end{tabular}
\caption{Router intervention with experts and action policy frozen.
Succ. measures full-episode success under each routing policy.
Regret is estimated separately from continuations that force the first expert
at fixed pre-action anchors, so it need not equal the difference between the
oracle's and the evaluated policy's full-episode success rates.
Gap closed is the fraction of the random-to-oracle success gap recovered by the router,
clipped at zero.}
\label{tab:router_intervention}
\end{table}

The learned router recovers 60.2\% of the random-to-oracle gap
(Table~\ref{tab:router_intervention}). It improves success by 10.9 and
11.8 percentage points over uniform routing and weight permutation,
respectively. It agrees with the oracle in 68.3\% of cases and reduces
regret from 0.247 to 0.118 relative to random routing.

\subsection{Causal Expert Specialization}

We compare natural expert usage with forced-expert capability and test
knockout and weight swap in a separate, paired intervention evaluation.

\begin{table}[t]
\centering
\small
\setlength{\tabcolsep}{1mm}
\begin{tabular}{@{}lrrrr@{}}
\toprule
\multicolumn{5}{@{}l}{\textbf{A.} Specialization statistics} \\
Variant & $I(E;P)$ & Use--cap. $\rho$ & Margin & Dead \\
\midrule
PA-MoE & 0.06 & 0.11 & 2.1 & 1 \\
CF-MoE & 0.34 & 0.62 & 10.8 & 0 \\
CF-MoE + random & 0.05 & 0.03 & 10.8 & 0 \\
\midrule
\multicolumn{5}{@{}l}{\textbf{B.} Paired interventions} \\
Variant & Pre (\%) & KO (pp) & Post (\%) & Swap (pp) \\
\midrule
PA-MoE & 54.762 & 1.607 & 51.667 & 3.095 \\
CF-MoE & 61.429 & 9.405 & 51.905 & 9.524 \\
CF-MoE + random & 48.333 & 1.012 & 49.286 & $-0.952$ \\
\bottomrule
\end{tabular}
\caption{Panel A reports expert--phase mutual information (nats), correlation
between selection frequency and forced-expert value, best-minus-mean value
within matched state groups (in percentage points), and dead experts. Panel B uses its own
three-seed, 140-task evaluation. Drops are
pre minus post. KO averages four separate removals. Post is success after
swapping the private adapters.}
\label{tab:expert_specialization}
\end{table}

CF-MoE increases the forced-expert margin from 2.1 to 10.8 percentage
points and the use--capability correlation from 0.11 to 0.62
(Table~\ref{tab:expert_specialization}A). In the separate intervention
evaluation, knockout and swap reduce success by 9.405 and 9.524
percentage points in CF-MoE, compared with 1.607 and 3.095 in PA-MoE. Random routing retains a margin of 10.8 percentage points
and has a signed swap drop of $-0.952$ percentage points.

\subsection{Mechanism Boundary and Efficiency}

We vary one factor at a time around a shared reference (horizon 32, delay
4, expert overlap 0.50). In percentage points, the CF--PA gap is 4.048
with immediate reward, 11.905 with terminal reward, 11.429 at horizon 50,
and 1.429 at overlap 0.90. The intervals at horizon 8 ($[-1.905,5.238]$)
and overlap 0.90 ($[-1.905,4.762]$) cross zero.
The intermediate levels show reversals, as detailed in
Table~\ref{tab:boundary-levels}. Within BFCL's single environment step,
expert selection and function-call generation remain distinct decisions.

\begin{table}[ht]
\centering
\small
\setlength{\tabcolsep}{1mm}
\begin{tabular}{@{}lrrrr@{}}
\toprule
\multicolumn{5}{@{}l}{\textbf{A.} Trainable capacity (millions)} \\
Method & Rank & Trainable & Active & \\
\midrule
Dense, active match & 42 & 45.761 & 45.761 & \\
Dense, total match & 138 & 150.356 & 150.356 & \\
PA-MoE / CF-MoE & -- & 150.280 & 45.685 & \\
\midrule
\multicolumn{5}{@{}l}{\textbf{B.} Costs (GPU-h)} \\
Method & Train & Diag. & Total & Succ./h \\
\midrule
Dense, rank 42 & 31.58 & 0.34 & 31.92 & -- \\
Dense, rank 138 & 44.58 & 0.57 & 45.15 & -- \\
PA-MoE & 31.947 & 2.153 & 34.100 & 1.494 \\
CF-MoE & 33.750 & 2.250 & 36.000 & 1.687 \\
\bottomrule
\end{tabular}
\caption{Capacity excludes the frozen backbone. Dense uses the nearest
integer ranks. Diagnostics replay the frozen Dense policy or force experts
at the final MoE checkpoint. Efficiency is success points per total GPU-hour.}
\label{tab:efficiency}
\end{table}

Each Dense rank exceeds its target by 75,771 parameters (0.1659\%
active and 0.0504\% total, respectively). Their total-cost seed SDs are
1.30 and 1.16 GPU-h. For PA-MoE and CF-MoE, success is 50.952\% and
60.714\%, and generation throughput is 109 and 104 tokens/s. CF-MoE
uses 5.64\% more training time and 5.57\% more total GPU-hours.

%% file: sections/5_conclusion.tex
\section{Conclusion}

CF-MoE uses a phase-aware expert contrast and its complementary action
residual to train step-routed sparse language agents. Gains persist at the
two measured 480-update settings and in the ALFWorld comparisons with
progress held fixed. On held-out terminal outcomes, shrinkage reduces
routing MAE by 2.23 percentage points relative to the raw contrast.

\section*{Acknowledgments}
\begingroup
\interlinepenalty=10000
The authors gratefully acknowledge financial support from the National Natural
Science Foundation of China (82595964), the Fundamental Research Funds for the
Central Universities (YG2025ZD26, JC202622), and the Shanghai Global Science
and Technology Partnership Plan of the Science and Technology Commission of
Shanghai Municipality (26HB2701400).
\par
\endgroup

%% file: supplementary/appendix.tex
\appendix
\raggedbottom
\setlength{\floatsep}{9pt plus 2pt minus 2pt}
\setlength{\textfloatsep}{12pt plus 2pt minus 3pt}
\setlength{\intextsep}{9pt plus 2pt minus 2pt}
\setlength{\dblfloatsep}{9pt plus 2pt minus 2pt}
\setlength{\dbltextfloatsep}{12pt plus 2pt minus 3pt}
\section{Appendix}

This appendix expands the methodological and experimental details of CF-MoE.
We first describe the complete training procedure and clarify the behavior of
the credit estimator. We then specify the evaluation and intervention
protocols used to support the main empirical claims. Limitations and the
ethical statement are included at the end.

\subsection{Additional Method Details}
\label{app:method-details}

\subsubsection{End-to-End Training Procedure}

CF-MoE alternates between expert-conditioned environment interaction and
decision-aligned policy optimization. During rollout, the router samples one
expert for each environment step, the selected shared--private policy generates
the complete action, and the rollout buffer stores the routing decision
together with the action, reward, phase descriptor, and local progress signal.
During optimization, valid interaction steps are grouped by comparison context
and selected expert. The resulting conditional statistics yield separate
router and expert advantages, which are applied only to the policy components
responsible for the corresponding decisions.

\begin{algorithm}[H]
\caption{Decision-aligned CF-MoE training}
\label{alg:cf-moe-training}
\begin{algorithmic}[1]
\REQUIRE Router $q_\phi$; shared and private policy parameters
$\{\Delta\theta_{\mathrm{sh}},\Delta\theta_1,\ldots,\Delta\theta_K\}$;
shrinkage strength $\alpha$
\FOR{each training iteration}
    \STATE Collect a rollout batch by sampling
    $e_t\sim q_\phi(\cdot\mid s_t)$ once per environment step
    \STATE Generate the complete action
    $a_t\sim\pi_{\Theta_{e_t}}(\cdot\mid s_t,e_t)$
    \STATE Execute the action and compute $p_t$ from post-action feedback
    \STATE Store $(s_t,e_t,a_t,r_t,z_t,p_t)$ and the old-policy
    log-probabilities
    \STATE Compute the base step credit $\widehat{G}_i$ and the component
    targets $Y_i^{\mathrm{R}}$ and $Y_i^{\mathrm{E}}$
    \STATE Group valid steps by $c_i=(\xi_i,z_i)$ and $(c_i,e_i)$ using
    the pre-action phase and the benchmark-specific matching keys
    \STATE Compute the routing-target means for observed groups
    \STATE Use Eq.~\ref{eq:shrunk-mean} when $n_{c,e}\ge2$. Use $\mu_c$
    for singletons and skip unobserved pairs
    \STATE Form $A_i^{\mathrm{R}}$ and $A_i^{\mathrm{E}}$ using
    Eq.~\ref{eq:factorized-advantages}
    \STATE Update the router with $\mathcal{L}_{\mathrm{R}}$
    \STATE Update the shared policy and the selected private experts with
    $\mathcal{L}_{\mathrm{E}}+\beta\mathcal{L}_{\mathrm{KL}}$
\ENDFOR
\end{algorithmic}
\end{algorithm}

\subsubsection{Behavior of the Shrinkage Estimator}

The shrinkage estimator in Eq.~\ref{eq:shrunk-mean} can be written as a convex
combination
\begin{equation}
    \widetilde{\mu}_{c,e}
    =\lambda_{c,e}\mu_{c,e}
    +(1-\lambda_{c,e})\mu_c,
    \qquad
    \lambda_{c,e}=\frac{n_{c,e}}{n_{c,e}+\alpha}.
    \label{eq:appendix-shrinkage-weight}
\end{equation}
Substituting Eq.~\ref{eq:appendix-shrinkage-weight} into the router advantage
gives
\begin{equation}
    A_i^{\mathrm{R}}
    =\lambda_{c_i,e_i}
    \left(\mu_{c_i,e_i}-\mu_{c_i}\right).
    \label{eq:appendix-router-shrinkage}
\end{equation}
These equations describe continuous shrinkage. In the implementation,
we use them for $n_{c,e}\ge2$, replace the expert mean with the context mean
when $n_{c,e}=1$, and skip unobserved pairs. The route contrast is zero for
singletons, and their action residuals are computed from the observed samples.

\paragraph{Self-inclusion and baseline error.}
Given the state and expert, an action-independent baseline preserves the
expected conditional score term. The same-batch mean includes the current
sample. For supported pairs, with fixed group membership and expert
assignments and conditionally independent samples, its weight in the
shrunk baseline is $w=(1+\alpha/N)/(n+\alpha)$, with group size $N$ and
expert count $n$. The expected action score term is scaled by $1-w$ under
these assumptions. Stop-gradient controls only backpropagation.

For an independent fixed prior $b$ and expert observations with mean $\mu$
and variance $\sigma^2$, let $\lambda=n/(n+\alpha)$. The shrunk estimate has
MSE $\lambda^2\sigma^2/n+(1-\lambda)^2(b-\mu)^2$. This is smaller than the
sample-mean MSE when
$(b-\mu)^2<\frac{1+\lambda}{1-\lambda}\,\sigma^2/n$.
The actual group prior overlaps with the expert samples, requiring a
covariance term. These conditions concern baseline estimation. They do not
establish unbiasedness or lower gradient variance for clipped PPO.

\subsubsection{Decision-Consistency and Gradient Boundaries}

Three implementation constraints preserve the semantics of the factorization.
First, routing occurs once per environment step and the sampled expert remains
fixed for every token of the corresponding action. Second, the recorded expert
is reused when evaluating both the old and current action policies, ensuring
that the PPO ratio compares probabilities on the same expert branch. Third,
route-side gradients are stopped at the pooled shared representation in
Eq.~\ref{eq:routing-representation}. Consequently,
$\mathcal{L}_{\mathrm{R}}$ updates the router, while
$\mathcal{L}_{\mathrm{E}}$ updates the shared adapter and only the private
adapter activated by the recorded routing decision.

\subsection{Additional Experimental Details}
\label{app:experiment-details}

\subsubsection{Benchmark-Specific Protocol}

Table~\ref{tab:appendix-benchmark-protocol} reports the benchmark-specific
choices needed to reproduce the main comparison from the verified run scripts.

\begin{table*}[!t]
\centering
\footnotesize
\setlength{\tabcolsep}{2pt}
\renewcommand{\arraystretch}{1.12}
\begin{tabular}{@{}p{0.11\textwidth}p{0.24\textwidth}p{0.09\textwidth}p{0.12\textwidth}p{0.23\textwidth}p{\dimexpr0.21\textwidth-10\tabcolsep\relax}@{}}
\toprule
Benchmark & Evaluation split & Max. steps & Meas./seed &
Checkpoint rule & Primary metric \\
\midrule
BFCL &
BFCL v4: 800 simple, multiple, and parallel examples &
1 call &
1 &
final checkpoint per seed &
Exact-call accuracy \\
WebShop &
WebShop-small test500 &
15 &
1 &
final step 8 per seed &
Strict task success \\
ALFWorld &
seen140 &
50 &
1 &
final step 120 per seed &
Strict task success \\
\bottomrule
\end{tabular}
\caption{Benchmark-specific main-evaluation protocol. Each reported seed is
measured once. The separate 480-update comparison uses Qwen3-1.7B on the
same WebShop and ALFWorld evaluation splits. Training rollout budgets are
reported in Table~\ref{tab:appendix-implementation}.}
\label{tab:appendix-benchmark-protocol}
\end{table*}

For all benchmarks, the compared methods use the same backbone,
initialization, task inputs, training rollout budget, update count, and decoding
configuration. Development data are used for recipe validation and mechanism
analysis; primary comparisons use the final checkpoint for each seed and are
computed on the evaluation splits listed in
Table~\ref{tab:appendix-benchmark-protocol}. Final result tables aggregate
three seeds, with one evaluation pass per seed. For the task-paired bootstrap
95\% confidence intervals, we average the paired CF-MoE minus PA-MoE outcome
for each task across seeds, then resample whole task IDs. Each resampled task
keeps both methods and all three checkpoint pairs together.
Here, ``measurement'' denotes one benchmark evaluation pass for one trained
seed, not an inference-rollout multiplicity over the same checkpoint.
Training rollout multiplicities are used only to collect optimization batches
and are reported in Table~\ref{tab:appendix-implementation}.

For Table~\ref{tab:efficiency}, training GPU-hours cover the post-SFT loop,
scheduled validation, and checkpoint saves. MoE analysis counts only the
final-checkpoint forced-expert continuations. Dense analysis counts diagnostic
replay with the frozen single policy.

\subsubsection{Terminal-Success Credit Calibration}
\label{app:calibration}

The reference set contains 20 held-out pre-action anchors with four
experts and four candidate first actions per expert. Five independent
continuations per action yield 1,600 trajectories. Only the first expert
is forced. Later steps use the checkpoint router and the remaining
50-step episode budget, with temperature 0.4 and top-$p$ 1.0. Credit
estimates use 931 separate trajectories, 6--18 per anchor--expert pair.

Each continuation receives $G=1$ for terminal success and $G=0$ otherwise.
Averaging five outcomes gives an action value. Equal weighting of the
four actions gives the expert value, and equal weighting of the four
experts gives the anchor value. The routing reference subtracts the anchor
value from each expert value. The action reference subtracts the expert value
from each action value. Estimates use the same scoring, design weights,
and centering before loss normalization. All 80 route pairs have nonzero
reference contrasts and enter sign agreement, Spearman correlation, and
AUROC, with positive contrasts as the AUROC positive class. Routing MAE
is 100 times mean absolute centered error. Action correlation uses 320
anchor--expert--action cells.

\subsubsection{Counterfactual and Interventional Metrics}

The mechanism analyses evaluate routing independently of the action policy
whenever possible. For an anchor context $i$, let
$\widehat{V}_{i,e}$ denote the estimated outcome obtained when expert $e$ is
forced while the remaining evaluation configuration is held fixed. The
counterfactual oracle selects
$e_i^\star=\arg\max_e\widehat{V}_{i,e}$, whereas the anti-oracle selects the
lowest-value expert. We report top-1 agreement between the learned router and
$e_i^\star$, rank correlation between router scores and
$\widehat{V}_{i,e}$, and mean route regret
\begin{equation}
    \operatorname{Regret}
    =\frac{1}{N}\sum_{i=1}^{N}
    \left(
    \max_e\widehat{V}_{i,e}
    -\widehat{V}_{i,\widehat{e}_i}
    \right),
    \label{eq:appendix-route-regret}
\end{equation}
where $\widehat{e}_i$ is the expert chosen by the evaluated router. The fraction
of the random-to-oracle success gap recovered by the learned router is
\begin{equation}
    \operatorname{GapClosed}
    =100\,
    \max\left(0,
    \frac{S_{\mathrm{learned}}-S_{\mathrm{random}}}
    {S_{\mathrm{oracle}}-S_{\mathrm{random}}}
    \right).
    \label{eq:appendix-gap-closed}
\end{equation}

Expert specialization is evaluated through complementary interventions.
Forced-expert evaluation measures the performance of each expert on matched
state groups; expert knockout removes one expert from the routing choices; and
weight swap permutes private expert parameters while holding the router fixed.
In the paired intervention panel, each seed evaluates the same 140 tasks.
Knockout removes one expert at a time and the router chooses among the
remaining experts. Differences are averaged equally over three seeds and,
for mean knockout, over the four removals. The swap assigns private
weights $E_1\leftarrow E_2$, $E_2\leftarrow E_3$, $E_3\leftarrow E_4$,
and $E_4\leftarrow E_1$. The router, shared adapter, and random-routing
rule for that panel are fixed before and after swap. Panel A estimates
$I(E;P)$ using the empirical joint and marginal choice and phase frequencies,
summing over nonzero joint counts with natural logarithms.

\subsubsection{Implementation and Reporting Checklist}

Table~\ref{tab:appendix-implementation} lists the implementation values that
must accompany the verified experimental results. Keeping these fields in one
place makes the comparison between CF-MoE and the architecture-matched PA-MoE
baseline auditable.

\begin{table*}[!t]
\centering
\small
\setlength{\tabcolsep}{4pt}
\renewcommand{\arraystretch}{1.10}
\begin{tabular}{@{}p{0.24\textwidth}p{\dimexpr0.76\textwidth-2\tabcolsep\relax}@{}}
\toprule
Configuration & Verified value \\
\midrule
Number of experts $K$ & 4 \\
Router size at 1.7B & Two biased linear layers, $2{,}048\to1{,}024\to5$. The four expert logits determine selection. The linear layers contain 2,103,301 parameters. \\
Trainable capacity at 1.7B & Shared adapter: 8,716,288. Per private expert: 34,865,152. Total: 150,280,197. Active per action: 45,684,741. Counts exclude the frozen backbone. \\
LoRA rank and target modules & shared rank 8, private rank 32; Q/K/V/O and gate/up/down projections; dropout 0.05 (0.03 for BFCL) \\
Shrinkage strength $\alpha$ & 4.0; minimum state--expert group size 2 \\
Progress weights $\eta_{\mathrm{R}},\eta_{\mathrm{E}}$ & route progress 0.5 and action progress 0.5 when progress signals are enabled \\
Step-credit weight $\lambda_{\mathrm{step}}$ & 1.0 for GiGPO step advantages; $\gamma=0.95$ \\
Router-loss weight $\lambda_{\mathrm{R}}$ & 1.0 for all benchmarks \\
Reference KL weight $\beta$ & 0.01 and enabled for all benchmarks \\
PPO clipping parameter $\epsilon$ & 0.2, with lower/upper clip 0.2 and clip-c 3.0 \\
Training learning rates and rollout batches & actor LR $2{\times}10^{-6}$ for BFCL/WebShop and $1{\times}10^{-6}$ for ALFWorld; BFCL group30$\times$3, WebShop batch30$\times$3, ALFWorld batch8$\times$4; SFT effective batch64 for all benchmarks \\
Decoding configuration & train temperature 0.7; evaluation temperature 0.7 for BFCL/WebShop and 0.4 for ALFWorld; top-p 0.95 for BFCL training and 1.0 for verl rollouts \\
Hardware and software versions & Python 3.11, transformers 4.57.6, bf16, one CUDA GPU per run. The PA/CF timing runs used one A100 80 GB each. \\
\bottomrule
\end{tabular}
\caption{Implementation details recovered from the verified training and
evaluation configurations.}
\label{tab:appendix-implementation}
\end{table*}

\subsubsection{Component, Backbone, and Grouping Comparisons}

The alternate-estimator comparison uses the same 40-task ALFWorld subset,
120 updates and three seeds, matching the MoE architecture, initialization,
and rollout budget within each comparison. The factorized configurations
use their configured progress term. The Qwen3-1.7B result for GiGPO is
also the Qwen3 row of the backbone comparison. HGPO follows
\citet{he2026hgpo}.

\begin{table*}[!t]
\centering
\small
\setlength{\tabcolsep}{1mm}
\begin{tabular}{@{}lccc@{}}
\toprule
Objective & 40 updates & 80 updates & 120 updates \\
\midrule
L00 & 36.905 / 0.1075 / 0.436 & 45.000 / 0.1150 / 0.447 & 46.429 / 0.2175 / 0.468 \\
L10 & 41.429 / 0.2075 / 0.464 & 46.667 / 0.1150 / 0.550 & 55.476 / 0.2450 / 0.604 \\
L01 & 36.429 / 0.1700 / 0.458 & 45.476 / 0.1000 / 0.484 & 54.286 / 0.0475 / 0.521 \\
L11 & 41.190 / 0.1650 / 0.493 & 50.000 / 0.1800 / 0.573 & 60.714 / 0.0375 / 0.660 \\
\bottomrule
\end{tabular}
\caption{ALFWorld success (\%) / route regret / follow-up return. Success averages three seeds. Regret and return use Seed A in a separate diagnostic.}
\label{tab:loss-trajectory}
\end{table*}
\begin{table*}[!t]
\begin{minipage}[t]{\columnwidth}
\centering
\small
\setlength{\tabcolsep}{1mm}
\begin{tabular}[t]{@{}lrrrl@{}}
\toprule
Comparison & Shared & CF & $\Delta$ & 95\% CI \\
\midrule
GiGPO & 50.000 & 64.167 & 14.167 & $[5.833, 23.333]$ \\
PPO with GAE & 37.500 & 49.167 & 11.667 & $[5.833, 18.333]$ \\
GRPO & 40.833 & 51.667 & 10.833 & $[4.167, 17.500]$ \\
RLOO & 54.167 & 63.333 & 9.167 & $[1.667, 16.667]$ \\
HGPO & 49.167 & 70.833 & 21.667 & $[12.500, 31.667]$ \\
Qwen2.5-1.5B & 65.833 & 80.833 & 15.000 & $[5.833, 24.167]$ \\
\bottomrule
\end{tabular}
\caption{Success (\%) and paired gains (percentage points) on the same 40-task ALFWorld subset. Estimator rows use Qwen3-1.7B. The last row compares PA-MoE and CF-MoE on Qwen2.5-1.5B.}
\label{tab:generalization-subset}
\end{minipage}\hfill
\begin{minipage}[t]{\columnwidth}
\centering
\small
\setlength{\tabcolsep}{1mm}
\begin{tabular}[t]{@{}rrrr@{}}
\toprule
$\alpha$ & Succ. ($\%$) & $\Delta$ (pp) & 95\% CI \\
\midrule
0 & $56.667 \pm 4.062$ & $2.381$ & $[-2.381, 7.143]$ \\
1 & $60.000 \pm 2.575$ & $5.714$ & $[0.952, 10.476]$ \\
4 & $60.714 \pm 5.393$ & $6.429$ & $[2.143, 10.714]$ \\
8 & $60.476 \pm 3.221$ & $6.190$ & $[1.667, 10.714]$ \\
\bottomrule
\end{tabular}
\caption{Shrinkage sensitivity at fixed progress. Differences are relative to shared credit with progress. The minimum-support rule stays active at $\alpha=0$.}
\label{tab:shrink-sensitivity}
\end{minipage}
\end{table*}
\begin{table*}[!t]
\centering
\small
\setlength{\tabcolsep}{1mm}
\begin{tabular}{@{}lrrrrr@{}}
\toprule
Key & Success (\%) & $\Delta$ (pp) & 95\% CI (pp) & Supported pairs (\%) & Low-support samples (\%) \\
\midrule
ID + phase & $58.095 \pm 6.158$ & $-2.619$ & $[-5.952, 0.714]$ & 38.911 & 40.885 \\
Current key & $60.714 \pm 5.393$ & $0.000$ & $[0.000, 0.000]$ & 29.682 & 51.823 \\
Current + history & $52.143 \pm 2.143$ & $-8.571$ & $[-12.143, -5.238]$ & 20.968 & 63.802 \\
\bottomrule
\end{tabular}
\caption{Grouping sensitivity on ALFWorld at $\alpha=4$. The current key adds the current raw observation to task ID and phase. Success is mean $\pm$ sample SD over three seeds.}
\label{tab:grouping-sensitivity}
\end{table*}

At fixed progress input, increasing $\alpha$ from 0 to 4 improves success
by 4.048 percentage points (95\% CI $[0.952,7.143]$). With $\alpha=0$, the interval
against shared credit includes zero.

In the final-update sample of 90 contexts per benchmark, multi-expert
contexts account for 88.9\%, 92.2\%, and 88.9\% on BFCL, WebShop,
and ALFWorld, respectively. Among observed context--expert pairs, 28.7\%,
47.0\%, and 48.2\% have at least two records. In the separate
12-batch ALFWorld support sample, 159 contexts have size counts
54/22/46/37, and 283 observed pairs have counts 199/69/13/2 for
sizes one through four. Of the 283 pairs, 84 meet the minimum
(29.682\%); of 384 records, 199 fall in singleton pairs (51.823\%).
These denominators apply to the cross-checkpoint sample.

\subsubsection{Additional Intervention Diagnostics}

\begin{table*}[!t]
\centering
\small
\setlength{\tabcolsep}{1mm}
\begin{tabular}{@{}llrrrl@{}}
\toprule
Factor & Level & PA (\%) & CF (\%) & $\Delta$ (pp) & 95\% CI (pp) \\
\midrule
Horizon & 8 & 57.619 & 59.286 & 1.667 & $[-1.905, 5.238]$ \\
Horizon & 16 & 57.381 & 63.095 & 5.714 & $[2.143, 9.286]$ \\
Horizon & 32$^\ast$ & 52.143 & 57.619 & 5.476 & $[1.667, 9.286]$ \\
Horizon & 50 & 51.905 & 63.333 & 11.429 & $[7.381, 15.238]$ \\
Reward delay & 0 (immediate) & 57.619 & 61.667 & 4.048 & $[0.952, 7.143]$ \\
Reward delay & 2 & 57.619 & 63.571 & 5.952 & $[3.095, 9.048]$ \\
Reward delay & 4$^\ast$ & 52.143 & 57.619 & 5.476 & $[1.667, 9.286]$ \\
Reward delay & 8 & 51.905 & 59.762 & 7.857 & $[4.286, 11.667]$ \\
Reward delay & Terminal & 44.524 & 56.429 & 11.905 & $[8.095, 15.952]$ \\
Expert overlap & 0.20 & 47.381 & 55.476 & 8.095 & $[4.762, 11.429]$ \\
Expert overlap & 0.50$^\ast$ & 52.143 & 57.619 & 5.476 & $[1.667, 9.286]$ \\
Expert overlap & 0.75 & 57.619 & 63.810 & 6.190 & $[2.619, 9.762]$ \\
Expert overlap & 0.90 & 57.143 & 58.571 & 1.429 & $[-1.905, 4.762]$ \\
\bottomrule
\end{tabular}
\caption{One factor varies around horizon 32, reward delay 4, and overlap 0.50. $^\ast$ marks the shared reference. Each method uses three seeds on the same 140 tasks. Intervals use 10,000 paired task resamples at fixed checkpoints.}
\label{tab:boundary-levels}
\end{table*}

\begin{table}[!htb]
\centering
\small
\setlength{\tabcolsep}{1mm}
\begin{tabular}{@{}lrrrr@{}}
\toprule
Variant & $E_1$ & $E_2$ & $E_3$ & $E_4$ \\
\midrule
PA-MoE & 2.381 & 1.190 & 2.857 & 0.000 \\
CF-MoE & 9.762 & 11.190 & 9.524 & 7.143 \\
CF-MoE + random route & 0.714 & 1.667 & 0.476 & 1.190 \\
\bottomrule
\end{tabular}
\caption{Signed success drops (percentage points) when disabling each expert in the paired evaluation of Table~\ref{tab:expert_specialization}B.}
\label{tab:expert-knockout-by-slot}
\end{table}

\begin{table}[!htb]
\centering
\small
\setlength{\tabcolsep}{1mm}
\begin{tabular}{@{}lrrrrr@{}}
\toprule
Case & $E_1$ & $E_2$ & $E_3$ & $E_4$ & Range \\
\midrule
1 & 15 & 8 & 5 & 6 & 0.50 \\
2 & 12 & 7 & 9 & 11 & 0.25 \\
\bottomrule
\end{tabular}
\caption{Expert-value examples. Each value is the success count out of 20 continuations. Range is the best minus worst expert success rate.}
\label{tab:expert-cases}
\end{table}
\begin{table}[!htb]
\centering
\small
\setlength{\tabcolsep}{1mm}
\begin{tabular}{@{}lrrl@{}}
\toprule
Variant & Success & Regret & Usage (\%) \\
\midrule
Shared & 54.286 & 0.1950 & 58.1 / 22.0 / 13.2 / 6.7 \\
Shared + LB & 53.571 & 0.1500 & 28.6 / 25.3 / 22.8 / 23.3 \\
Factorized & 60.714 & 0.0375 & 39.5 / 29.8 / 18.0 / 12.7 \\
Factorized + LB & 62.381 & 0.0800 & 28.0 / 26.4 / 24.5 / 21.1 \\
\bottomrule
\end{tabular}
\caption{Load balancing at fixed progress on ALFWorld. Success (\%) averages three seeds. Regret and expert usage use Seed A, with usage measured over 1,000 actions.}
\label{tab:load-balance}
\end{table}

The load-balancing objective adds $0.01\sum_e(\bar q_e-1/4)^2$,
where $\bar q_e$ is the average routing probability in the batch.
With factorized credit it changes success from 60.714\% to 62.381\%
and Seed A regret from 0.0375 to 0.0800. These are point estimates.

In the BFCL diagnostic, three fixed Qwen3-1.7B checkpoints each use 64
paired minibatches from the same rollouts. Within a fixed 32-dimensional
projection for each head, the mean covariance trace decreases from
0.006488 to 0.004860 for routing (25.1\%) and from 0.003588 to 0.003340
for action generation (6.9\%). These within-head measurements apply
to the evaluated projections and checkpoints.

\subsubsection{Claim--Evidence Map}

\textbf{Overall effectiveness.} Table~\ref{tab:main_results} reports nine
benchmark--backbone comparisons at the original budgets. Panel B adds
the two measured 480-update comparisons. Table~\ref{tab:generalization-subset}
uses the 40-task ALFWorld subset.

\begingroup
\interlinepenalty=10000
\textbf{Credit grounding.} Table~\ref{tab:credit_grounding} compares three
estimators using held-out terminal outcomes. Shrinkage reduces route MAE by
2.23 percentage points relative to the raw contrast.\par
\endgroup

\textbf{Objective alignment.} Table~\ref{tab:loss_ablation} compares the
component losses and target-intervention controls. In
Table~\ref{tab:loss-trajectory}, regret and follow-up return use Seed A.
The fixed-progress comparisons hold feedback constant within each pair.

\textbf{Routing and specialization.} Table~\ref{tab:router_intervention}
varies the inference router. Table~\ref{tab:expert_specialization}A reports
specialization measures, and Panel B reports signed effects in a separate
paired intervention evaluation.

\textbf{Boundary and cost.} Table~\ref{tab:boundary-levels} reports the
tested conditions, including intervals crossing zero at horizon 8 and
overlap 0.90. Table~\ref{tab:efficiency} separates the parameter counts, training
costs, Dense replay costs, and MoE forced-expert analysis.

\subsection{Limitations}

The current framework depends on reliable phase descriptors, progress evidence, and recorded routing decisions. Noisy phase grouping can reduce the comparability of routing outcomes, while task-specific progress signals may limit transfer across environments. Conditional means may also be unreliable for rare context--expert pairs despite shrinkage. The alternate-estimator and second-backbone results cover a 40-task subset.
Boundary results describe the tested settings and the
task-paired intervals condition on the measured checkpoints. Finally, CF-MoE
is designed for environment-step sparse expert policies and may require adaptation for dense policies or token-level routing architectures.

\subsection{Ethical Statement}

This work studies reinforcement learning for language agents in simulated interactive environments. The main ethical risks are inherited from autonomous agent systems: agents may learn unsafe action preferences if trained with poorly specified rewards, and stronger agent policies may be misused in real-world automation settings. Deployment therefore requires environment-specific safety constraints, monitoring, and human oversight.